\documentclass[11pt]{article}
\usepackage[preprint]{acl}
\usepackage{times,latexsym}
\usepackage[T1]{fontenc}
\usepackage[utf8]{inputenc}
\usepackage{amsmath,amssymb,booktabs,graphicx,placeins,float,microtype,array}
\title{SCOPE: Answer-Space-Guided Information Acquisition for LLM Agents}
\author{\normalfont Jinchen Guan$^{1,*}$\hspace{2.5em}Kangcheng Deng$^{1,*}$\\[13pt]
  \normalfont $^{1}$Fudan University\\[5pt]
  {\normalfont\small $^{*}$These authors contributed equally to this work.}}
\hypersetup{pdfauthor={Jinchen Guan, Kangcheng Deng}}
\newcommand{\Scope}{\textsc{Scope}}
\begin{document}
\lefthyphenmin=2
\righthyphenmin=3
\maketitle
\raggedbottom
\begin{abstract}
An agent can guess the right answer before it has enough evidence or keep asking questions after the answer is clear. Final accuracy misses both errors. We present SCOPE, a training-free framework for deciding what to ask and when to stop. A large language model (LLM) translates the task rules into executable constraints. After each reply, a solver checks which answers remain consistent with the evidence. The agent asks questions to distinguish these answers and stops when only one remains, even if some facts are unknown. We apply this approach to logical reasoning, arithmetic problems, and password identification. On Logic-Q-MT with Qwen3.5-9B, replacing an LLM's stopping decision with the solver test improves correct, evidence-supported completion by 41.3 to 61.3 percentage points across two query policies. With the solver handling stopping, switching from a language model selector to symbolic search more than halves the mean query count for each of three models on this task.
\end{abstract}

\section{Introduction}
Suppose an agent must decide whether a customer qualifies for a refund. The policy requires a receipt and either an unopened item or a documented defect. Once the customer confirms that they have a receipt and the item is unopened, asking about defects serves no purpose. If the item has been opened, however, the same question can decide the case. How can a language agent tell which question matters next and recognize when it already has enough evidence?

In multi-turn evaluations, language agents often commit to an answer too early or spend their budget on unproductive questions \citep{laban,mtinfoseek,arbench,alien}. These behaviors can be hard to distinguish from successful reasoning. A customer may in fact qualify for a refund even when the agent never checks for a receipt. Conversely, an agent that verifies every condition can reach the same decision at a greater cost to the customer.

A useful distinction is between uncertainty about the situation and uncertainty about the answer. Several situations can support the same decision. Once the evidence rules out every competing answer, the agent can stop. Decision-focused active learning formalizes this idea by grouping hypotheses according to the decisions they support \citep{golovin2010,javdani2014}. In an interactive language task, the agent must first recover these groups from rules expressed in text and connect them to the questions it can ask.

\begin{figure*}[t]
\centering\includegraphics[width=\textwidth]{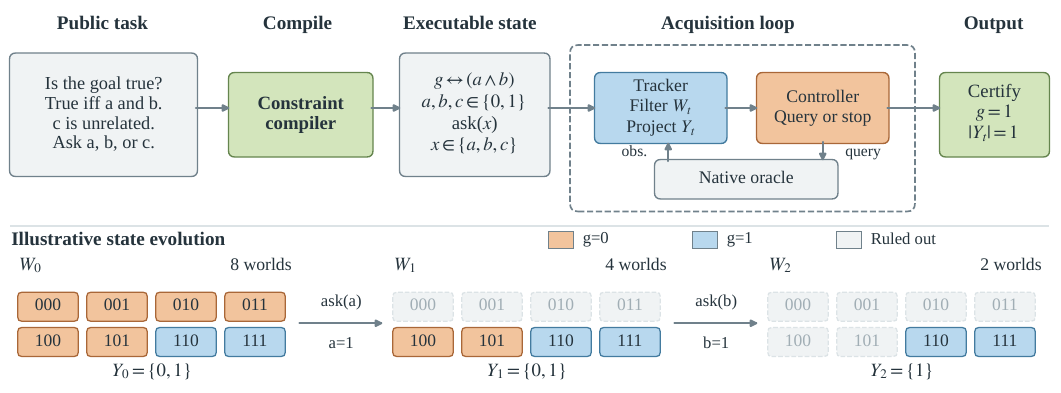}
\caption{\Scope{} compiles public rules and updates the feasible answers after each query. In this illustrative example, tiles represent possible worlds grouped by answer. Each observation eliminates the faded worlds. After observing $a$ and $b$, all surviving worlds agree on the goal even though $c$ is unknown.}
\label{fig:framework}
\end{figure*}

We introduce \Scope{}, a training-free framework that makes the possible answers explicit (Figure~\ref{fig:framework}). A large language model (LLM) compiles the public rules into constraints once. A solver then checks which answers remain possible after each observation. This representation supports two decisions. A query policy chooses which fact to acquire next, while a stopping rule checks whether the observations already determine the answer.

We vary one decision at a time on Logic-Q-MT. Whether a language model or a search algorithm selects the questions, the solver's stopping test helps the agent submit answers supported by the evidence. With this test in place, the main difference between selectors is how many questions they ask. We also match the mean query count of depth-three search with a simpler policy. After each reply, it finds a smallest set of questions that would settle the answer and asks one of them.

The form of the evidence varies across tasks. In arithmetic, a missing quantity can cancel out of the target expression. In a verifier game, several hidden rules can imply the same password. We show how to recognize both cases and measure the effect of errors in translating the rules.

\section{Related Work}
\paragraph{Interactive dialogue.} In rule-based dialogue, agents ask about missing conditions in a written policy \citep{sharc,emt}. Interactive benchmarks test how agents acquire facts across multiple turns \citep{twentyq,arbench,questbench,mtinfoseek}. Recent methods learn when to clarify a request and which question to ask \citep{futureturns,askbench,cigask,vaguebench}, or train agents to track beliefs across turns \citep{t3}. Other studies ask whether a model had the evidence it needed to answer correctly \citep{missing,sufficientcontext}. Agree-or-Ask uses agreement between sampled responses to decide when to stop \citep{aoa}. We instead check whether any alternative answer is compatible with the compiled rules and the observed replies.

\paragraph{Information acquisition.} UoT and BED-LLM plan with uncertainty estimates from language models \citep{uot,bedllm}. LIPS ranks question programs by information gain \citep{lips}, and GoT plans against an adversarial respondent \citep{got}. SAGE-Agent uses tool constraints to weigh information against cost \citep{sage}, while DIVA optimizes expected decision utility \citep{diva}. Our stopping test draws on decision-region identification \citep{golovin2010,javdani2014}. Each answer defines a region of possible worlds. The agent can test whether a single region remains independently of how it ranks questions.

\paragraph{Neuro-symbolic reasoning.} LINC, Logic-LM and SatLM translate text into programs for logical reasoning \citep{linc,logiclm,satlm}. LDPC decomposes Boolean policies to elicit missing facts \citep{ldpc}. We reuse a compiled program throughout the interaction. Each reply restricts its feasible solutions, giving the query policy and the stopping rule a common state across tasks (Appendix~\ref{app:related}).

\section{Method}
Figure~\ref{fig:framework} illustrates the central operation. A task has eight possible assignments to three Boolean variables. The answer depends on two of them. After two positive replies, two assignments survive, but both imply the same answer. \Scope{} can therefore submit it without asking about the third variable.

\subsection{Problem definition and notation}
The agent receives public rules, a target question and an interface for asking about hidden facts. A \emph{world} $w$ specifies one possible configuration of those facts. Let $W_0$ be the worlds allowed by the rules and $g:W_0\to\mathcal{Y}$ map each world to its answer. An action $a_i$ produces an observation $o_i$. Given history $h_t=((a_i,o_i))_{i=1}^t$, we update the worlds and answers after each reply,
\begin{align}
 W_t &= \{w\in W_{t-1}:o_t\in O(w,a_t,h_{t-1})\},\label{eq:worlds}\\
 Y_t &= \{g(w):w\in W_t\}.\label{eq:answers}
\end{align}
Here $O(w,a,h)$ contains the replies allowed in world $w$ after history $h$. A fixed oracle answers from one world $w^\star$. An adaptive oracle may choose any reply that keeps the history consistent. The agent chooses from legal actions $\mathcal{A}(h_t)$ with costs $c(a,h_t)$. Its objective is to determine the answer within budget while minimizing the total cost $\sum_i c(a_i,h_{i-1})$.

\subsection{Constraint compiler}
The compiler translates the public rules, target and query interface into a program that represents $W_0$, $g$ and the effect of a reply. The language model sees only the public task. Each task has a validator and an adapter that translates between the program and the environment's actions and replies.

For Logic, the model extracts facts, implications and a signed goal. The validator checks the vocabulary, public facts, goal, rule count and satisfiability. For Arithmetic, it extracts equations and checks that exact substitution yields an affine expression in the permitted inputs. After one unsuccessful retry, Logic uses a parser for the public templates and Arithmetic falls back to native model reasoning.

For TurnBench, the compiler translates each candidate rule into a predicate on three digits. We evaluate it on all 125 codes and check its predictions against the positive and negative examples in the prompt. A failed check allows one repair using these examples. If validation still fails, the episode ends unresolved. Appendix~\ref{app:compiler_details} gives the schemas and validation procedures.

\subsection{Answer-space tracking and stopping}
\paragraph{Boolean logic.} The tracker stores the rules as a formula $F$ in conjunctive normal form and the observed literals as $L_t$. It runs two satisfiability (SAT) checks, one for $F\land L_t\land g$ and one for $F\land L_t\land\neg g$. Each satisfiable formula contributes one possible answer. The agent can ask about a permitted variable when both values remain feasible. It excludes the goal and previously queried variables. A yes or no adds a literal. An abstention consumes an attempt and leaves the formula unchanged.

For example, write the refund rule as $g\leftrightarrow r\land(u\lor d)$, where $r$, $u$ and $d$ stand for a receipt, an unopened item and a defect. After observing $r$, both SAT checks succeed. Observing $u$ makes the negative check fail. Observing $\neg u$ instead leaves both answers possible, so the agent asks about $d$.

\paragraph{Affine arithmetic.} Substitution over the rationals yields $z=b+\sum_{i\in U}\alpha_i x_i$, where $U$ indexes the unobserved inputs. For example, if $z=(x+y)-(y-3)$, asking for $x$ suffices because $y$ cancels. Under the benchmark's independent-input semantics, varying any input with a nonzero coefficient changes $z$ while leaving the other inputs fixed. The agent must therefore query each such input. Together their values determine $z$, so the number of nonzero coefficients gives the minimum query count when these inputs are legal to acquire.

\paragraph{Verifier game.} Each card has several criteria, one of which is active. A world selects one active criterion per card such that exactly one password satisfies them all. Classic reveals the verifier labels, while Nightmare also requires tracking their possible permutations. A query asks a verifier whether a proposed code satisfies its active criterion. The tracker intersects the current set of worlds with those predicting the observed pass or fail response, using bit masks for efficiency. Projecting the survivors onto their passwords yields $Y_t$. Several choices of active criteria can still imply the same password.

\paragraph{Stopping rule.} \Scope{} submits $y$ when $Y_t=\{y\}$. We call this \emph{singleton stopping}. If the compilation is faithful and updates preserve every compatible world, a fixed true world $w^\star$ belongs to $W_0$ and survives each observation by induction. Its answer must therefore be $y$. For a consistent adaptive oracle, every world still compatible with the history gives the same answer. An empty set or solver failure leaves the task unresolved.

This test gives a certificate under the compiled rules. To evaluate the agent, we use an independent benchmark evaluator to check both the submitted answer and whether the evidence determines it under the original rules. We call the joint outcome \emph{correct-and-sufficient completion} (C/S).

\begin{table*}[t]
\small\centering\setlength{\tabcolsep}{9pt}\begin{tabular}{llrrrrrr}
\toprule
& & \multicolumn{2}{c}{C/S $\uparrow$} & \multicolumn{2}{c}{Raw cost} & \multicolumn{2}{c}{Failure-aware $\downarrow$} \\
\cmidrule(lr){3-4}\cmidrule(lr){5-6}\cmidrule(lr){7-8}
Task & Model & RA & SCOPE & RA & SCOPE & RA & SCOPE \\
\midrule
Logic & Qwen4-35B-A3B & 65/150 & \textbf{150/150} & 3.08 & 2.00 & 7.77 & \textbf{2.00} \\
 & Qwen3.5-9B & 45/150 & \textbf{150/150} & 4.53 & 2.00 & 9.39 & \textbf{2.00} \\
 & GPT-OSS-20B & 29/150 & \textbf{150/150} & 2.21 & 2.00 & 9.37 & \textbf{2.00} \\
\midrule
Arithmetic$^\dagger$ & Qwen4-35B-A3B & 135/150 & \textbf{150/150} & 2.49 & 2.49 & 3.35 & \textbf{2.49} \\
 & Qwen3.5-9B & 144/150 & \textbf{150/150} & 4.54 & 2.55 & 4.79 & \textbf{2.55} \\
 & GPT-OSS-20B & 137/150 & \textbf{146/150} & 3.11 & 2.67 & 3.92 & \textbf{2.92} \\
\midrule
TurnBench & Qwen4-35B-A3B & \textbf{35/44} & 34/44 & 9.57 & 5.98 & 24.14 & \textbf{23.57} \\
 & Qwen3.5-9B & 13/44 & \textbf{27/44} & 9.02 & 4.25 & 59.18 & \textbf{34.91} \\
 & GPT-OSS-20B & 10/44 & \textbf{18/44} & 18.11 & 3.30 & 66.09 & \textbf{49.95} \\
\bottomrule
\end{tabular}

\caption{End-to-end results for the native reasoning agent (RA) and \Scope{}. C/S counts correct submissions supported by sufficient evidence. Cost counts query attempts in Logic and Arithmetic, and verifier calls plus rounds in TurnBench. Failure-aware cost penalizes unsuccessful episodes. $\dagger$ Arithmetic uses a post-hoc replay of matched RA trajectories on compiler rejection (Appendix~\ref{app:fallback}). Bold marks the better or tied C/S and failure-aware cost.}
\label{tab:main}
\end{table*}

\subsection{Answer-directed acquisition}
If several answers remain, the agent asks a legal question or stops unresolved if none is available within budget. Arithmetic directly queries inputs with nonzero coefficients. Logic and TurnBench require choosing among queries whose usefulness depends on earlier replies.

\paragraph{Bounded search.} Minimax search scores each question by its worst-case cost. Let $s_{a,o}$ denote the state after query $a$ and reply $o$ in state $s$. For depth $d>0$, we use
\begin{equation}
V_d(s)=\min_{a\in A'}\left[c(a,s)+\max_{o\in O'_a} V_{d-1}(s_{a,o})\right],\label{eq:minimax}
\end{equation}
where $A'$ contains the retained legal actions at $s$ and $O'_a$ contains the modeled replies to $a$. A state with a single feasible answer has value zero. At the depth limit, a heuristic estimates the cost of an unresolved state. The controller executes the first action and replans after the actual reply.

We use depth three (Depth-3) in both tasks. Logic considers feasible yes and no replies at unit cost. In TurnBench, a round permits up to three verifier calls on one proposal, and a game allows up to 20 rounds. The state records the proposal and remaining slots. Testing another verifier in the current round costs one, while opening a round and testing a verifier costs two. Appendix~\ref{app:experiments} gives the search limits and heuristics.

\paragraph{Sufficient-set replanning.} In Logic, we can also find a smallest set of questions whose joint answers determine the goal. MinimalSet tests a candidate set $S$ by asking a SAT solver for two worlds that agree on $S$ but have opposite goals. If such a pair exists, every sufficient set must include at least one variable on which the two worlds differ. A hitting-set solver finds a smallest set satisfying the constraints collected so far. We repeat the test until no counterexample remains. MinimalSet asks one question from the resulting set and recomputes it after the reply.

\paragraph{One-step alternatives.} We also evaluate depth-one search (Depth-1) and two policies that assume a uniform distribution over feasible Logic worlds. Answer information gain (Answer IG) maximizes the expected reduction in answer entropy. The EC$^2$-style policy counts pairs of worlds with different answers. It favors queries that eliminate at least one member of as many pairs as possible in expectation. All of these Logic controllers use the same tracker and stopping test.

\section{Experiments}
We compare \Scope{} with native reasoning on three tasks (Table~\ref{tab:main}). We then study the roles of stopping, query selection and compilation.

\begin{table*}[t]
\small\centering\setlength{\tabcolsep}{4pt}\begin{tabular*}{\textwidth}{@{\extracolsep{\fill}}llrrrrrrr@{}}
\toprule
\multicolumn{2}{c}{Policy} & \multicolumn{3}{c}{Correct answers} & \multicolumn{2}{c}{Timing (\%)} & \multicolumn{2}{c}{Query cost} \\
\cmidrule(lr){1-2}\cmidrule(lr){3-5}\cmidrule(lr){6-7}\cmidrule(lr){8-9}
Selector & Stopper & Total & Unsupported & C/S $\uparrow$ & Early & Late & Raw & Failure-aware $\downarrow$ \\
\midrule
LLM & LLM & 99 & 42 & 57 & 54.7 & 32.0 & 3.780 & 8.840 \\
LLM & Singleton & 149 & 0 & 149 & 0.0 & 0.0 & 4.887 & 4.893 \\
\addlinespace[2pt]
Depth-3 & LLM & 111 & 23 & 88 & 30.7 & 48.0 & 3.167 & 6.887 \\
Depth-3 & Singleton & 150 & 0 & \textbf{150} & 0.0 & 0.0 & 2.000 & \textbf{2.000} \\
\bottomrule
\end{tabular*}

\caption{Query selection and stopping on the same 150 Logic episodes with Qwen3.5-9B. Correct answers split into those supported by the evidence (C/S) and those that are unsupported. Early and late give the percentages of episodes with a premature submission or an extra query after sufficient evidence. Costs are means over all episodes.}
\label{tab:factorial}
\end{table*}

\subsection{Experimental setup}
\paragraph{Tasks.} We use 150 episodes each from Logic-Q-MT (Logic) and GSME-Q-MT-Ext (Arithmetic) \citep{mtinfoseek}. Logic uses the adversarial oracle with forbidden alternatives and a ten-attempt budget. The Logic episodes form 75 groups by public rule structure. In Arithmetic the agent can ask for one permitted input per turn. In TurnBench-MS \citep{turnbench}, we evaluate 44 Classic games. Separate experiments with public rules isolate query selection from language model compilation (Appendix~\ref{app:experiments}).

\paragraph{Models and baseline.} We evaluate Qwen4-35B-A3B, Qwen3.5-9B and GPT-OSS-20B on a single RTX 3090. The native reasoning agent (RA) uses the model's reasoning mode to choose questions and submit an answer through the task's own interface. \Scope{} uses the same model for compilation, followed by Depth-3 in Logic and TurnBench or direct input selection in Arithmetic.

\paragraph{Metrics.} We report C/S over all episodes, including failures. Raw cost $c$ counts query attempts in Logic and Arithmetic, and verifier calls plus opened rounds ($Q+R$) in TurnBench. Since an immediate guess incurs little cost, we also report a failure-aware cost. It equals $c$ on success and $\max(c,P)$ on failure, with $P=11$ for Logic and Arithmetic and $P=80$ for TurnBench. Paired 95\% confidence intervals (CIs) use 10,000 bootstrap resamples of source groups.

\subsection{End-to-end results}
\paragraph{Boolean logic.} All three models reach 150/150 C/S with \Scope{}, averaging two queries per episode (Table~\ref{tab:main}). Native reasoning completes 65, 45 and 29 episodes for Qwen4, Qwen3.5 and GPT-OSS, respectively. The native GPT-OSS agent asks nearly as few questions as \Scope{} (2.21 vs.\ 2.00), yet the evidence supports a correct submission in only 29 episodes.

\paragraph{Affine arithmetic.} On compiler rejection, we replay the corresponding RA trajectory in a post-hoc evaluation. The replay uses the same public prompt and interaction budget. We charge for the failed compilation. Qwen4 and Qwen3.5 reach 150/150 C/S and GPT-OSS reaches 146/150, a 6.0-point gain over RA for GPT-OSS (95\% CI [2.7, 10.0]).

For GPT-OSS, all 88 exact programs succeed. On the 62 rejected programs, matched RA succeeds in 58 cases. With reasoning disabled and a smaller token budget, the fallback succeeds in seven, giving 95/150 overall. Appendix~\ref{app:fallback} compares both policies on the same episodes. Separately, with public equations, the controller attains the minimum query count on all 524 diagnostic problems.

\begin{figure}[!htbp]
\centering\includegraphics[width=\columnwidth]{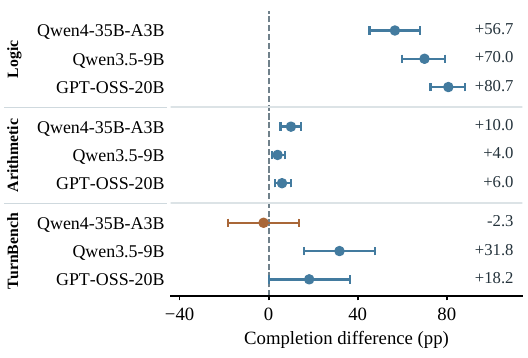}
\caption{Change in C/S relative to native reasoning, in percentage points. Bars show paired 95\% intervals. Arithmetic uses the matched fallback replay.}
\label{fig:paired}
\end{figure}

\paragraph{Verifier game.} In Classic, Qwen3.5 improves from 13 to 27 completions out of 44 (Figure~\ref{fig:paired}). The paired interval lies above zero for Qwen3.5, spans zero for Qwen4 and starts at zero for GPT-OSS. With predicates taken directly from the public rule catalog, the same controller solves all 44 games. Section~\ref{sec:linguistic} examines how predicate accuracy affects game outcomes.

\begin{table*}[!t]
\small\centering\setlength{\tabcolsep}{5pt}\begin{tabular*}{\textwidth}{@{\extracolsep{\fill}}lrrrrrrrrr@{}}
\toprule
& \multicolumn{3}{c}{Qwen4-35B-A3B} & \multicolumn{3}{c}{Qwen3.5-9B} & \multicolumn{3}{c}{GPT-OSS-20B} \\
\cmidrule(lr){2-4}\cmidrule(lr){5-7}\cmidrule(lr){8-10}
Controller & C/S & Q & Time (s) & C/S & Q & Time (s) & C/S & Q & Time (s) \\
\midrule
LLM Selector & 144 & 4.600 & 1.909 & 149 & 4.887 & 2.639 & 147 & 5.467 & 1.485 \\
Depth-1 & \textbf{150} & 3.213 & \textbf{0.010} & \textbf{150} & 3.213 & \textbf{0.015} & \textbf{150} & 3.213 & \textbf{0.017} \\
Answer IG & \textbf{150} & 2.160 & 0.061 & \textbf{150} & 2.160 & 0.060 & \textbf{150} & 2.160 & 0.060 \\
EC$^2$-style & \textbf{150} & 2.053 & 0.055 & \textbf{150} & 2.053 & 0.057 & \textbf{150} & 2.053 & 0.056 \\
Depth-3 & \textbf{150} & \textbf{2.000} & 0.874 & \textbf{150} & \textbf{2.000} & 0.857 & \textbf{150} & \textbf{2.000} & 0.859 \\
MinimalSet & \textbf{150} & \textbf{2.000} & 0.042 & \textbf{150} & \textbf{2.000} & 0.043 & \textbf{150} & \textbf{2.000} & 0.043 \\
\bottomrule
\end{tabular*}

\caption{Query policies on Logic with the same compiled rules and singleton stopping within each model. C/S counts completions out of 150. Q is the mean number of attempts. Controller time excludes compilation. Bold marks the best value in each column.}
\label{tab:shared}
\end{table*}

\subsection{Separating stopping and acquisition}
\label{sec:factorial}
Does the agent fail because it asks the wrong questions, or because it misjudges when to answer? We use either an LLM or Depth-3 to select queries. For each selector we compare an LLM stopper with singleton stopping (Table~\ref{tab:factorial}). All four combinations share the compiled rules, legal questions and ten-attempt budget on the same 150 Logic episodes with Qwen3.5-9B.

The LLM stopper sees the task text, compiled constraints, observations, available questions and budget. Its prompt asks it to stop as soon as the evidence determines the answer. It must decide whether to continue or submit a truth value without seeing the solver's set of possible answers. The LLM selector receives the possible answers to help choose a question. Once a single answer remains, both stopping policies read out that answer if they stop. Before then, an LLM submission uses the model's own answer. A shared continuation rule allows the model to request more evidence after the answer is determined (Appendix~\ref{app:factorial}).

\paragraph{When does the agent stop?} With LLM selection, the LLM stopper gives 99 correct answers. In 42 of those cases, both answers are still compatible with the observations. This leaves 57 supported completions. In 48 episodes the agent keeps asking after it has sufficient evidence. Of these, 39 eventually end in a supported answer. Final accuracy obscures both behaviors.

Singleton stopping raises C/S from 57 to 149 with LLM selection, a gain of 61.3 percentage points (95\% CI [51.3, 71.3]). With Depth-3, it raises C/S from 88 to 150, a gain of 41.3 points [32.0, 51.3]. Neither combination with singleton stopping submits prematurely or asks another question after the independent evaluator finds the evidence sufficient.

\paragraph{Which questions does the agent ask?} With singleton stopping, replacing the LLM selector with Depth-3 raises C/S from 149 to 150 but reduces mean queries from 4.887 to 2.000 (2.887 fewer, 95\% CI [2.387, 3.380]). With the LLM stopper, the same change in selector raises C/S from 57 to 88. It also reduces unsupported correct answers from 42 to 23. The benefit of choosing better questions thus depends on how the agent decides to stop.

\paragraph{Why can a better stopping rule cost more?} With LLM selection, singleton stopping increases mean attempts by 1.107 despite eliminating late queries. An agent that would have guessed early now continues to gather evidence. Accounting for failed episodes reverses the comparison, with mean cost falling from 8.840 to 4.893. With Depth-3, the same stopping rule improves both cost measures.

\subsection{Controller comparisons}
We next use singleton stopping throughout and vary the query policy across all three models (Table~\ref{tab:shared}). Depth-3 reduces mean attempts relative to LLM selection by 56.5\%, 59.1\% and 63.4\% for Qwen4, Qwen3.5 and GPT-OSS. On this Logic set, every evaluated symbolic policy completes all 150 episodes. Answer IG and the EC$^2$-style policy average 2.160 and 2.053 queries. MinimalSet matches Depth-3 at 2.000 with about one twentieth of its controller time.

\paragraph{Effect of sufficient-set size.} We group problems by the smallest number of questions that would determine the answer for every possible reply pattern if chosen in advance. The minimum is one, two or three questions, with 50 episodes in each group. This gives a mean minimum nonadaptive set size of two.

Table~\ref{tab:strata} shows where the policies diverge. When one question suffices, all symbolic policies match Depth-3. For sets of size three, Depth-1 uses 2.24 extra attempts on average, compared with 0.44 for Answer IG and 0.16 for the EC$^2$-style policy. MinimalSet matches Depth-3 in each group.

\begin{table}[!htbp]
\small\centering\setlength{\tabcolsep}{4pt}\begin{tabular*}{\columnwidth}{@{\extracolsep{\fill}}lrrr@{}}
\toprule
 & \multicolumn{3}{c}{Minimum sufficient-set size} \\
\cmidrule(lr){2-4}
Controller & 1 & 2 & 3 \\
\midrule
LLM selector & 2.16 & 3.18 & 3.32 \\
Depth-1 & 0.00 & 1.40 & 2.24 \\
Answer IG & 0.00 & 0.04 & 0.44 \\
EC$^2$-style & 0.00 & 0.00 & 0.16 \\
MinimalSet & 0.00 & 0.00 & 0.00 \\
\bottomrule
\end{tabular*}

\caption{Mean query excess relative to Depth-3 at each exact minimum nonadaptive set size (Qwen3.5-9B). Each column contains 50 episodes from 25 source groups, under shared compilation and singleton stopping. Zero denotes a tie in mean queries; it does not imply identical trajectories.}
\label{tab:strata}
\end{table}

\begin{figure}[!htbp]
\centering\includegraphics[width=\columnwidth]{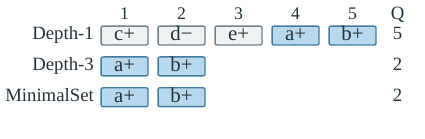}
\caption{Recorded Logic queries in order, with predicates renamed. Signs denote observed truth values. The highlighted replies together determine the answer.}
\label{fig:trace}
\end{figure}

\paragraph{A recorded example.} The difference is visible in a separate public-rule Logic episode with 18 candidate questions (Figure~\ref{fig:trace}). Every first question receives the same worst-case score at depth one. The tie-breaking rule leads Depth-1 to ask about $c$, $d$ and $e$ before it reaches $a$ and $b$. Depth-3 identifies $a$ and $b$ as sufficient. MinimalSet finds the same pair by eliminating counterexamples (Appendix~\ref{app:case}).

\paragraph{Round-dependent cost.} On 149 Classic games with public rules, Depth-3 reduces mean $Q+R$ from 7.215 to 7.040 relative to Depth-1. On Qwen4's 44 compiled games, the saving is 4.36\% at the same completion rate. In 149 Nightmare games with hidden label permutations, Answer IG and Depth-3 both solve every game, but mean $Q+R$ is 13.53 for Answer IG and 15.50 for Depth-3.

\subsection{Linguistic robustness and compiler fidelity}
\label{sec:linguistic}
\begin{figure}[!htbp]
\centering\includegraphics[width=\columnwidth]{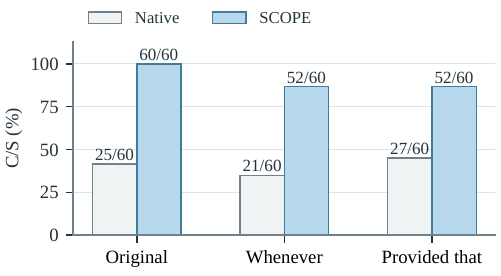}
\caption{C/S on 60 paired Logic episodes with Qwen3.5-9B. Both rewrites preserve the meaning of the original rules.}
\label{fig:paraphrase}
\end{figure}

\paragraph{Equivalent rules.} We rewrite the rules in 60 Logic episodes from 30 source groups. One rewrite replaces the conditional \emph{if} with \emph{whenever}. The other states the conclusion first using \emph{provided that} and reverses rule order. Bidirectional SAT checks confirm equivalence for all 120 rewrites. The facts, goals, legal questions and feedback protocol stay fixed. We hold the compiler and parser fixed across wording variants.

With either rewrite, \Scope{} compiles 52 of 60 problems and completes all 52 (Figure~\ref{fig:paraphrase}). The other eight fail before the first question. This accounts for the entire drop from 60/60 on the original rules ($-13.3$ points, 95\% CI [$-26.7,-3.3$] for each rewrite). Mean raw queries fall because the agent never begins those eight interactions. Failure-aware cost rises from 2.00 to 3.20 and 3.27. By comparison, the native agent completes 25, 21 and 27 episodes with the original, \emph{whenever} and \emph{provided that} rules, respectively (Table~\ref{tab:rewrite}).

\begin{table}[!htbp]
\small\centering\setlength{\tabcolsep}{1.85pt}\begin{tabular*}{\columnwidth}{@{\extracolsep{\fill}}lrrrrrrrrr@{}}
\toprule
Model & \multicolumn{3}{c}{Logic} & \multicolumn{3}{c}{Arithmetic} & \multicolumn{3}{c}{Game} \\
\cmidrule(lr){2-4}\cmidrule(lr){5-7}\cmidrule(lr){8-10}
 & E & F & V & E & F & V & E & F & V \\
\midrule
Qwen4-35B-A3B & 150 & 0 & 0 & 149 & 1 & 0 & 32 & 0 & 3 \\
Qwen3.5-9B & 144 & 6 & 0 & 144 & 6 & 0 & 26 & 0 & 1 \\
GPT-OSS-20B & 144 & 6 & 0 & 88 & 62 & 0 & 18 & 0 & 3 \\
\bottomrule
\end{tabular*}

\caption{Compiler outcomes. E counts exact programs after repair and before fallback, F counts fallbacks, and V counts false certificates. Each model faces 150 Logic problems, 150 Arithmetic problems and 44 games.}
\label{tab:compiler}
\end{table}

\paragraph{From rules to answers.} We check the compiled rules against the reference semantics after each episode (Table~\ref{tab:compiler}). In Logic, the template parser recovers all six rejected cases per model for Qwen3.5 and GPT-OSS. In TurnBench, 76 of the 132 model--game pairs have exact predicates. All 76 lead to supported completions. Another 46 yield no executable tracker. Of the ten with executable but incorrect predicates, three lead to supported answers and seven to false certificates. The controller can still identify the right password if a mistaken predicate leaves the decisive observations unchanged. We count a certificate as false when the tracker reports a unique password but the benchmark rejects the answer or its supporting evidence.

\subsection{Computational cost}
On Logic with Qwen3.5, \Scope{} averages 21.67 seconds per episode, including 20.80 seconds for compilation. The native agent averages 231.38 seconds. Corresponding times for \Scope{} and native reasoning are 9.12 and 57.80 seconds for Qwen4, and 6.95 and 168.01 seconds for GPT-OSS.

The stopping rule determines how much model inference remains after compilation. With Qwen3.5 and Depth-3, the LLM stopper generates an average of 8,575 tokens after compilation. Singleton stopping requires no further model calls. With LLM selection, the agent still makes a model call for each question, but generates only 41 tokens on average after compilation when the solver handles stopping. Appendix~\ref{app:factorial} gives calls, tokens and times for all four combinations.

\section{Discussion}
\paragraph{What makes a question informative?} Consider a variable that is independent of the goal and equally likely to be true or false. Asking about it eliminates half the feasible worlds, yet it leaves the answer distribution unchanged. In Figure~\ref{fig:framework}, $c$ has exactly this property under a uniform distribution over assignments. Asking about $a$ also eliminates four of the eight worlds for either reply. A negative reply settles the answer immediately. A positive reply leaves the answer dependent on $b$ alone. Thus the two questions remove the same number of worlds, but only one can bring the agent closer to a decision.

We test this distinction by changing only what information gain measures. In a separate set of 150 Logic episodes with public rules, maximizing information about the entire world (World IG) takes 6.97 queries on average and yields 129 supported completions. Maximizing information about the answer takes 2.09 queries and yields 150 (Table~\ref{tab:publiccontrollers}). Both policies use the same stopping test and compute their scores over the same initial worlds. Changing which uncertainty the agent tries to reduce affects both the questions it asks and its chances of finishing within budget.

\paragraph{Controller time and total time.} For Qwen3.5, replacing Depth-3 with MinimalSet reduces controller time from 0.857 to 0.043 seconds while preserving the two-query average. Both controllers use the same compiled rules. Including compilation, mean time falls from 21.67 to 20.86 seconds per episode, a saving of about 4\%. The large speedup in search translates into a modest reduction in total time because compilation accounts for most of the cost.

\paragraph{Choosing a controller.} The recorded trace in Figure~\ref{fig:trace} illustrates a reason to look beyond the next reply. Two questions can jointly resolve a goal even if neither guarantees an answer on its own. MinimalSet exploits this structure directly, avoiding a search over possible reply sequences. In Arithmetic, the coefficients identify the required inputs before the first question. In a verifier game, the order can change the cost of asking the same questions. A verifier call that fits into the current round saves the cost of opening another one. The stopping condition stays the same in all three tasks, while the choice of query reflects what each interaction costs.

\section{Conclusion}
\Scope{} tracks which answers are compatible with the rules and the replies an agent has received. This lets the agent stop as soon as the evidence settles the question, even when other facts remain unknown. On Logic-Q-MT, testing for a unique answer improves supported completion under both query policies. With that test fixed, choosing questions that distinguish competing answers cuts interaction cost, and a sufficient-set controller matches depth-three search in mean queries.

\FloatBarrier
\section*{Limitations}
We evaluate structured tasks with predefined query interfaces. The certificates apply to these formal task models. The certificate is conditional on faithful compilation and sound updates; it is not a test of compiler correctness. Executable semantic errors, failed compilation, and context exhaustion remain possible. The Logic parser fallback is template-dependent. A mistranslated rule can therefore produce a false certificate. Extra queries cannot always reveal the error. For example, two arithmetic expressions over the same inputs receive identical leaf values, whereas verifier feedback can contradict a compiled predicate. Incomplete compiler logs leave some failures unexplained.

The factorial experiment uses one model, a specified LLM stopper without the SAT-derived answer set, and a shared continuation rule after singleton. It does not isolate deterministic enforcement from access to solver results or equalize inference cost. The two Arithmetic fallbacks differ in both reasoning mode and token budget. We evaluated the matched policy post hoc by replaying RA trajectories, so its latency is an estimate. The controlled rewrites use two rule transformations, 30 groups, and no human naturalness ratings. They do not establish generalization to arbitrary language or interaction interfaces.

The rewritten subset has higher native completion on the original wording than the full cohort (41.7\% versus 30.0\%). The controller analysis covers minimum sufficient sets of size one to three. The mean size of two is not a general lower bound on adaptive cost. In development probes, we found no strict multistep advantage in 30 AppWorld cases \citep{appworld}, and static acquisition dominated or tied in DataBench-API and QA4PC \citep{databench,qa4pc}. These probes are separate from the held-out evaluation.

The Logic grouping is reconstructed from public structure; undisclosed generator ancestry and pretraining exposure are unknown. TurnBench's 44 games give limited resolution, and Nightmare is a distinct mode. Exact diagnostics do not establish optimality on arbitrary tasks. Deployments differ in family, precision, tokenizer, reasoning protocol and runtime. Wall time includes implementation and cache effects. CPU timings may come from different hosts. Paired intervals quantify source-group variation, not familywise coverage or evidence of equivalence when they include zero. We do not compare complete implementations of all closely related modern systems.

\section*{Ethical considerations}
We ran models locally on public benchmarks. We recruited no participants and made no decisions affecting individuals. The supplementary material excludes credentials, weights, and raw third-party data with uncertain redistribution rights. OpenAI \mbox{ChatGPT} was used for literature organization, manuscript editing, and deterministic arithmetic consistency checks.

\bibliography{references}
\appendix
\raggedbottom
\section{Implementation and experimental details}
\label{app:experiments}
We keep the original and confirmation cohorts separate. Only the evaluator has access to the hidden assignment, active criteria and target answer.

\paragraph{Compiler interface.} Illustrative Logic fields are \texttt{facts}, \texttt{rules} (premises and conclusion) and \texttt{goal}; a leading exclamation mark represents negation. Arithmetic uses \texttt{variables}, \texttt{facts}, \texttt{equations}, and \texttt{goal}. The TurnBench compiler uses card headings, criterion wording, and explicit examples, returning a Boolean expression. Structural validation and offline semantic equivalence are distinct. The supplement includes prompts and model configurations.

\subsection{Cohorts, deployment and inference}
We evaluate three feedback protocols on 150 separate public-rule Logic episodes. The native adversarial oracle forbids alternatives (Restricted). We also allow alternatives (Open) or use a fixed partial assignment with possible abstention (Partial). The two 44-game Classic cohorts are evaluated separately. For the CPU analysis we use 149 eligible games in each mode, Classic and Nightmare. Two release configurations lack a unique compatible solution; eligibility is fixed by the native active-criterion intersection and configured answer. Qwen4 uses UD-IQ4\_XS with CPU BF16 Engram; Qwen3.5 uses BF16; GPT-OSS uses MXFP4 experts with BF16 or exactly widened FP32 non-expert tensors. Deployments use llama.cpp CUDA on a single RTX 3090 (24 GB) with a 65,536-token context, FP16 KV caches and one request at a time.

Cross-model requests use temperature 0, top-p 1 and seed 42. Logic RA requests thinking with a 4,096 completion cap (2,048 reasoning budget); compilation and selection request non-thinking with caps of 4,096 and 256. Arithmetic RA requests thinking with cap 4,096; the compiler requests non-thinking with cap 4,096. The non-reasoning fallback has a 2,048-token cap. The matched fallback reuses RA. In TurnBench, RA and the compiler both request thinking, with completion/reasoning caps of 7,680/6,144 and 1,152/768, respectively. GPT-OSS uses the backend's medium/none interface in place of the thinking flag, with budget zero for none. These are requested settings, not equal realized compute. Paired equal-tail intervals use 10,000 source-group bootstrap samples with seed 42. One GPT-OSS native TurnBench run exceeded the context limit and counts as a failure. Group-bootstrap intervals do not claim familywise coverage or equivalence when they include zero.

\subsection{Compiler validation and fallback}
\label{app:compiler_details}
\paragraph{Boolean logic.} The LLM returns facts, rules, and a signed goal. An implication $l_1\land\cdots\land l_k\to l$ becomes $\neg l_1\lor\cdots\lor\neg l_k\lor l$. Validation checks structure, vocabulary, explicit facts, goal, rule count, and satisfiability. One retry is allowed; a deterministic parser for the public templates is the fallback. Matching rule counts does not prove semantic fidelity. 

\paragraph{Affine arithmetic.} The compiler transcribes variable declarations, facts, equations, and goal; it checks identifiers, explicit constants, equation count, leaf eligibility, and executable acyclic affine expansion over rationals. After one unsuccessful retry, the matched policy replays the RA trajectory (Table~\ref{tab:main}). The other policy uses a separate trajectory with reasoning disabled. Both policies share the compiler and affine controller. For Qwen3.5, the client uses \texttt{enable\_thinking}; for GPT-OSS it requests medium reasoning or none (zero reasoning budget). The compiler rejection flag determines the route before any interaction. Appendix~\ref{app:fallback} compares their outcomes and costs.

\paragraph{Verifier game.} In TurnBench-MS, each public card specifies candidate criteria, one of which is secretly active. The TurnBench compiler translates each criterion into a Boolean expression on three digits in $\{1,\ldots,5\}$, evaluates all 125 codes, checks explicit positive and negative examples, and permits one example-directed repair. It does not use stronger structural or cross-compiler repair or a public-rule fallback. A separate public-rule diagnostic constructs predicates from the released catalog.

\subsection{Acquisition algorithm and search details}
\begin{enumerate}
\item Compile public task; validate, repair and use configured fallback if necessary. If no artifact or fallback is available, stop unresolved.
\item Initialize the tracker and query budget. Project feasible worlds onto the goal.
\item If the state is nonempty and the answer singleton, submit its value. Otherwise generate legal informative actions; stop unresolved if none remain or the budget is exhausted.
\item Choose an action using the specified controller, execute it in the native environment, parse its response and update the state. Repeat Step 2's projection.
\end{enumerate}
\paragraph{Logic search.} The unresolved penalty is 11, search depth is three, and per-action unit cost is one. An unresolved nonterminal node initializes its value to $11+d$ before minimizing over actions. The implementation memoizes subproblems, limits a decision to 10,000 states or five seconds, and breaks root ties by immediate certifying branches, goal connectivity and lexical order. Timeout falls back to available one-step scores. Depth ablations change only depth. The affine controller queries the lexically first remaining legal nonzero-support leaf.
\paragraph{Round-aware search.} The game controller uses the same state and time limits. It deduplicates equivalent partitions under the same proposal and capacity. Let $k=|Y(s)|$, $m$ be surviving worlds, $q$ unused verifier slots (zero before the first proposal), and $r$ opened rounds. Costs are scaled by $10^4$. The leaf value is zero for $k=1$ and $200\cdot 10^4$ for $k=0$ or $n>q+3(20-r)$, where $n=\lceil\log_2 k\rceil$ for $k>1$. Otherwise with $\lambda=1$ for the $Q+R$ objective,
\begin{align*}
H(s)={}&10^4(101+n+\lambda R_{\min})\\
 &+\min(6000,47k)\\ &+\min(3000,145\ell(m)),
\end{align*}
where $R_{\min}=\lceil\max(0,n-q)/3\rceil$ and $\ell$ is integer bit length. Scaled action cost is $10^4(1+\lambda\mathbf{1}_{\text{new round}})$. The root ranks proposals by best immediate query, retains six and preserves same-round queries. It ranks deduplicated actions by one-step score and partition statistics, retaining six. Deeper nodes use the retained proposals. Memoization, pruning, and a top-root one-step timeout fallback bound the search. This heuristic is not a calibrated expected query count.

\paragraph{MinimalSet implementation.} Two SAT copies of the current formula are constrained to opposite goals. An iterative cardinality-constrained hitting-set search eliminates witnesses that agree on a proposed sufficient set. The controller queries one member, then replans; it is not a fixed nonadaptive policy. It can fall back to a verified full set or one-step selection on incomplete search. The exact nonadaptive diagnostic is distinct from this replanning policy. Logic models feasible yes/no branches and handles actual abstentions through the adapter; TurnBench permits three verifier calls per round and 20 rounds. The public-rule and gold diagnostics use separately labeled compilation arms.

\begin{figure*}[!t]
\centering\includegraphics[width=\textwidth]{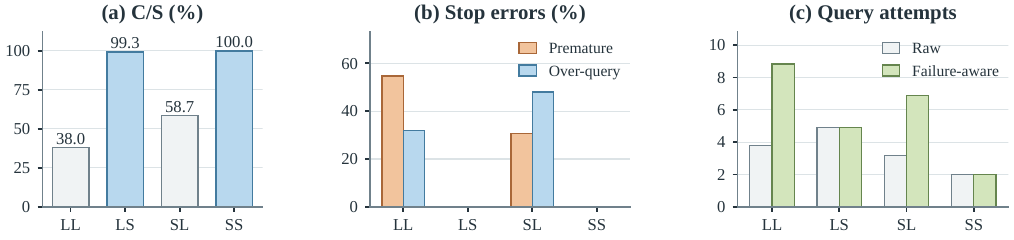}
\caption{Separating reliability from acquisition efficiency (Qwen3.5-9B, 150 paired Logic episodes). Left: C/S by selector and stopper (first and second letters; L = LLM, S = symbolic). Middle: premature answer and over-query rates, with unresolved cases retained in denominators. Right: mean raw and failure-aware query cost. Stopping improves C/S under either selector; raw cost alone rewards early failure.}
\label{fig:factorial}
\end{figure*}

\subsection{Factorial protocol and metrics}
\label{app:factorial}
The factorial notation LL, LS, SL and SS designates the selector followed by the stopper. L denotes an LLM and S a symbolic procedure (Depth-3 selection or singleton stopping). All four policies use the same fixed compiled program. The LLM selector receives public text, compiled constraints, observed literals, possible goal truth values, candidates, and remaining budget. The LLM stopper receives the same public task, compiled program, observations, candidates and budget, but not the possible goal values. Its prompt asks it to stop only when evidence determines the goal, otherwise continue. The response schema is a JSON object with a single decision chosen from \texttt{STOP\_TRUE}, \texttt{STOP\_FALSE}, and \texttt{CONTINUE}. A malformed decision gets one repair; repeated invalid format defaults to CONTINUE. At a singleton, a stop uses the symbolic readout even if the model's raw answer differs. If the model stops before singleton, its answer is submitted. Beyond singleton, CONTINUE selects the first legal informative candidate in both arms. This contrasts the implemented stopping mechanisms, with a common post-singleton continuation policy, not the raw answer generator. The LLM stopper does not receive the SAT-derived goal-value set; this comparison does not isolate access to symbolic computation from enforcement of a deterministic stopping rule. A tool-assisted LLM stopper is not evaluated. The model uses temperature 0, top-p 1, seed 42, 4,096 completion limit and 2,048 reasoning budget for the stopper; selector limit is 256.

Let $t^\star$ be the earliest observed prefix at which the independent evaluator deems the evidence sufficient, and $T$ the number of attempts at termination. Premature stop is submission without true sufficiency; over-query is $T>t^\star$ when $t^\star$ exists. Unresolved episodes remain in the denominator; excess queries $T-t^\star$ are undefined if sufficiency is never reached. The paired excess-query comparison conditions on both arms reaching sufficiency. Singleton stopping saves 1.662 excess attempts with LLM selection (68 pairs, 95\% CI [1.284, 2.030]) and 2.298 with Depth-3 (104 pairs, [1.856, 2.769]). The C/S interaction $(SS-SL)-(LS-LL)$ is $-20.0$ points [$-31.3,-9.3$]. A false certificate is a reported internal verification without external C/S. The stopper's output is not itself a certificate. Table~\ref{tab:factorial} in the main paper and Tables~\ref{tab:factorialextra}--\ref{tab:factorialci} report outcomes over all 150 episodes per arm. Figure~\ref{fig:factorial} visualizes these outcomes. The two singleton-stopping conditions reuse recorded trajectories; the LLM-stopper conditions use the same tasks.

\begin{table}[H]
\small\centering\setlength{\tabcolsep}{3pt}\begin{tabular}{lrrrrr}
\toprule
Policy & C/S & Correct & Submitted & Early (\%) & Late (\%) \\
\midrule
LL & 57 & 99 & 139 & 54.7 & 32.0 \\
LS & 149 & 149 & 149 & 0.0 & 0.0 \\
SL & 88 & 111 & 134 & 30.7 & 48.0 \\
SS & 150 & 150 & 150 & 0.0 & 0.0 \\
\bottomrule
\end{tabular}

\caption{Factorial outcomes on Qwen3.5-9B. C/S, correct and submitted counts are out of 150; Early and late denote premature submission and over-query percentages.}
\label{tab:factorialextra}
\end{table}
\begin{table}[H]
\small\centering\setlength{\tabcolsep}{3pt}\begin{tabular}{lrrrrr}
\toprule
Policy & Q & F & Calls & Tokens & Time (s) \\
\midrule
LL & 3.780 & 8.840 & 7.81 & 9863 & 222.98 \\
LS & 4.887 & 4.893 & 4.89 & 41 & 23.50 \\
SL & 3.167 & 6.887 & 4.17 & 8575 & 195.84 \\
SS & 2.000 & 2.000 & 0.00 & 0 & 21.67 \\
\bottomrule
\end{tabular}

\caption{Factorial costs for Qwen3.5-9B. Q and F give raw and failure-aware mean attempts. Calls and generated tokens exclude compilation. Wall time includes compilation and depends on the deployment.}
\end{table}
\begin{table}[H]
\small\centering\begin{tabular}{llrl}
\toprule
Contrast & Metric & $\Delta$ & 95\% CI \\
\midrule
LS--LL & C/S & 61.3 & [51.3, 71.3] \\
 & Early & $-54.7$ & [$-65.3,-43.3$] \\
 & Q & 1.107 & [0.413, 1.833] \\
 & F & $-3.947$ & [$-4.513,-3.387$] \\
SS--SL & C/S & 41.3 & [32.0, 51.3] \\
 & Early & $-30.7$ & [$-41.3,-20.0$] \\
 & Q & $-1.167$ & [$-1.687,-0.667$] \\
 & F & $-4.887$ & [$-5.593,-4.173$] \\
SS--LS & Q & $-2.887$ & [$-3.380,-2.387$] \\
\bottomrule
\end{tabular}

\caption{Paired factorial contrasts. C/S and Early are percentage-point changes; Q and F are raw and failure-aware mean attempts. Group bootstrap, 75 groups.}
\label{tab:factorialci}
\end{table}

\subsection{Controlled language perturbation}
We selected 30 of 75 groups by stratified fixed-hash selection and kept the compiler and fallback unchanged. One rewrite uses \emph{whenever} for implications. The other puts the conclusion first with \emph{provided that} and reverses the rule order. The independent parser maps these constructions back to formal clauses; both directions of implication between original and reconstructed formulas are checked by SAT, with identical facts, goal, variable set, forbidden actions, and other message contents. We use this parser only for evaluation. All 120 rewrites pass. For each agent we reuse the 60 trajectories collected with the original wording. We resample the 30 source groups. Table~\ref{tab:rewrite} reports all outcomes. Against native reasoning, the paired C/S gains in points are 58.3 [41.7, 75.0] for the original rules, 51.7 [30.0, 73.3] for \emph{whenever} and 41.7 [21.7, 60.0] for \emph{provided that}. No rewrite produces a false certificate.
\begin{table}[H]
\small\centering\setlength{\tabcolsep}{2pt}
\begin{tabular}{llrrrrr}
\toprule
Wording & Policy & C/S & Correct & Q & F & Unresolved \\
\midrule
Original & RA & 25 & 40 & 4.50 & 8.48 & 0 \\
Original & SCOPE & 60 & 60 & 2.00 & 2.00 & 0 \\
Whenever & RA & 21 & 40 & 3.12 & 8.60 & 0 \\
Whenever & SCOPE & 52 & 52 & 1.73 & 3.20 & 8 \\
Provided that & RA & 27 & 40 & 4.83 & 8.38 & 0 \\
Provided that & SCOPE & 52 & 52 & 1.80 & 3.27 & 8 \\
\bottomrule
\end{tabular}

\caption{Controlled wording variants. All denominators are 60; Q and F are raw and failure-aware mean attempts. Relative to the original rules, each rewrite changes SCOPE's C/S by $-13.3$ pp (95\% CI [$-26.7,-3.3$]).}
\label{tab:rewrite}
\end{table}

\section{Additional experimental results}
\label{app:results}
Tables~\ref{tab:robust} and~\ref{tab:publiccontrollers} use the original 150 public-rule Logic episodes, separate from the confirmation set. Table~\ref{tab:costs} gives standalone costs. On failure, the fixed penalty is charged under Fixed; Max charges the greater of the penalty and actual cost.
\begin{table}[H]
\small\centering\setlength{\tabcolsep}{3pt}\setlength{\tabcolsep}{2.5pt}
\begin{tabular}{llrrr}
\toprule
Oracle & Controller & C/S & Q & Time (s) \\
\midrule
Restricted & One-step & 150/150 & 3.15 & 0.014 \\
Restricted & Depth-3 & 150/150 & 2.00 & 0.920 \\
Open & One-step & 150/150 & 2.92 & 0.018 \\
Open & Depth-3 & 150/150 & 2.01 & 1.483 \\
Partial & One-step & 148/150 & 3.08 & 0.013 \\
Partial & Depth-3 & 148/150 & 2.27 & 0.840 \\
\bottomrule
\end{tabular}

\caption{Feedback protocols on 150 public-rule Logic episodes. Q is mean queries; the partial oracle may abstain.}
\label{tab:robust}
\end{table}
\begin{table}[H]
\small\centering\begin{tabular}{lrrr}
\toprule
Controller & C/S & Q & Time (s) \\
\midrule
Depth-1 & 150 & 3.15 & 0.016 \\
Depth-2 & 150 & 2.40 & 0.161 \\
Depth-3 & 150 & 2.00 & 0.898 \\
MinimalSet & 150 & 2.00 & 0.047 \\
Answer IG & 150 & 2.09 & 0.055 \\
World IG & 129 & 6.97 & 0.130 \\
EC$^2$-style & 150 & 2.01 & 0.052 \\
Expected cost & 150 & 2.05 & 2.462 \\
\bottomrule
\end{tabular}

\caption{Classical controllers on public-rule Logic with restricted feedback. C/S counts completions out of 150; Q is mean queries. Exact search on 30 separate instances gives 2.00 mean optimal worst-case queries. MinimalSet replans after observations.}
\label{tab:publiccontrollers}
\end{table}
\begin{table}[H]
\small\centering\setlength{\tabcolsep}{3pt}\begin{tabular*}{\columnwidth}{@{\extracolsep{\fill}}llrl@{}}
\toprule
Task & Model & $\Delta$ pp & 95\% CI \\
\midrule
Logic & Qwen4-35B-A3B & +56.7 & [45.3, 68.0] \\
 & Qwen3.5-9B & +70.0 & [60.0, 79.3] \\
 & GPT-OSS-20B & +80.7 & [72.7, 88.0] \\
Arith. & Qwen4-35B-A3B & +10.0 & [5.3, 14.7] \\
 & Qwen3.5-9B & +4.0 & [1.3, 7.3] \\
 & GPT-OSS-20B & +6.0 & [2.7, 10.0] \\
Game & Qwen4-35B-A3B & $-2.3$ & [$-18.2$, 13.6] \\
 & Qwen3.5-9B & +31.8 & [15.9, 47.7] \\
 & GPT-OSS-20B & +18.2 & [0.0, 36.4] \\
\bottomrule
\end{tabular*}

\caption{Paired end-to-end C/S differences (SCOPE minus native reasoning), percentage points; group-bootstrap 95\% intervals. Arithmetic uses matched fallback replay.}
\end{table}
\paragraph{Matched controllers.} On the confirmation set, controller comparisons share archived compiler outputs. When replaying an interaction, we require an exact trajectory match before reusing evaluator scores. Answer IG and EC$^2$-style have mean excess queries relative to Depth-3 of 0.160 [0.080, 0.253] and 0.053 [0.013, 0.107], respectively. In the separate 30-instance public-rule diagnostic with restricted feedback, no instance had a strictly lower optimal adaptive worst-case cost than its minimum nonadaptive set size.

\subsection{Recorded Logic case}
\label{app:case}
A public-rule episode with restricted feedback contains 71 implication clauses and 18 informative initial candidates. At depth one, actions tie with a root score of 12. The controller breaks ties by counting branches that immediately determine the answer and then by lexical order. Depth-three assigns score 2 to two variables and 3 to the others. Minimum-set replanning finds the same sufficient pair using eight witnesses (21 solver checks). Figure~\ref{fig:trace} shows actual observations, with predicates renamed for readability.

\subsection{Depth effects and computation}
\begin{table}[H]
\small\centering\setlength{\tabcolsep}{3pt}\begin{tabular*}{\columnwidth}{@{\extracolsep{\fill}}lrrl@{}}
\toprule
Model & n & $\Delta$ cost & 95\% CI \\
\midrule
CPU & 149 & $-0.174$ & [$-0.295,-0.054$] \\
Qwen4-35B-A3B & 44 & $-0.273$ & [$-0.455,-0.114$] \\
Qwen3.5-9B & 44 & $-0.136$ & [$-0.273,-0.023$] \\
GPT-OSS-20B & 44 & $-0.227$ & [$-0.477,-0.045$] \\
\bottomrule
\end{tabular*}

\caption{Round-aware depth ablation: Depth-3 minus Depth-1 mean $Q+R$. We use 149 public-rule Classic games on CPU and 44 compiled games per model. For Qwen3.5-9B, changing the resampling order yields [$-0.273,0$].}
\end{table}

\begin{table}[H]
\small\centering\setlength{\tabcolsep}{1.8pt}\begin{tabular}{@{}llrrrrrr@{}}
\toprule
Task & Policy & C/S & Q & Fixed & Max & Calls & Time (s) \\
\midrule
\multicolumn{8}{@{}l}{\textbf{Qwen4-35B-A3B}} \\
Logic & RA & 65/150 & 3.08 & 7.77 & 7.77 & 4.08 & 57.80 \\
 & SCOPE & 150/150 & 2.00 & 2.00 & 2.00 & 1.00 & 9.12 \\
Arith.$^\dagger$ & RA & 135/150 & 2.49 & 3.35 & 3.35 & 3.49 & 10.65 \\
 & SCOPE & 150/150 & 2.49 & 2.49 & 2.49 & 1.03 & 7.55 \\
Game & RA & 35/44 & 9.57 & 24.14 & 24.14 & 13.61 & 357.86 \\
 & SCOPE & 34/44 & 5.98 & 23.57 & 23.57 & 17.68 & 27.62 \\
\midrule
\multicolumn{8}{@{}l}{\textbf{Qwen3.5-9B}} \\
Logic & RA & 45/150 & 4.53 & 9.39 & 9.39 & 5.55 & 231.38 \\
 & SCOPE & 150/150 & 2.00 & 2.00 & 2.00 & 1.12 & 21.67 \\
Arith.$^\dagger$ & RA & 144/150 & 4.54 & 4.79 & 4.79 & 5.54 & 238.21 \\
 & SCOPE & 150/150 & 2.55 & 2.55 & 2.55 & 1.27 & 25.52 \\
Game & RA & 13/44 & 9.02 & 59.18 & 59.18 & 12.75 & 656.27 \\
 & SCOPE & 27/44 & 4.25 & 34.91 & 34.91 & 17.25 & 275.25 \\
\midrule
\multicolumn{8}{@{}l}{\textbf{GPT-OSS-20B}} \\
Logic & RA & 29/150 & 2.21 & 9.37 & 9.37 & 7.77 & 168.01 \\
 & SCOPE & 150/150 & 2.00 & 2.00 & 2.00 & 1.07 & 6.95 \\
Arith.$^\dagger$ & RA & 137/150 & 3.11 & 3.92 & 3.92 & 4.11 & 36.40 \\
 & SCOPE & 146/150 & 2.67 & 2.92 & 2.92 & 3.48 & 24.47 \\
Game & RA & 10/44 & 18.11 & 66.09 & 66.09 & 27.84 & 486.25 \\
 & SCOPE & 18/44 & 3.30 & 49.95 & 49.95 & 17.25 & 37.13 \\
\bottomrule
\end{tabular}

\caption{End-to-end acquisition and standalone computation. Q: query attempts or $Q+R$; Fixed and Max: fixed-penalty and failure-aware cost. Game calls include attributed compilation. RA: native reasoning. Arithmetic$^\dagger$ uses matched fallback replay. SCOPE time for Arithmetic sums recorded component times.}
\label{tab:costs}
\end{table}
\subsection{Arithmetic fallback policies}
\label{app:fallback}
Table~\ref{tab:fb_counts} pairs the two fallback policies by episode. Of the 62 programs rejected for GPT-OSS, both policies succeed on six episodes, RA alone on 52, the non-reasoning fallback alone on one and neither on three. Only RA succeeds on the six rejections for Qwen3.5. Both policies succeed on the single rejection for Qwen4. All 88 exact GPT-OSS programs yield supported answers. The non-reasoning fallback yields $88+7=95$ completions ($-28.0$ points relative to RA), compared with $88+58=146$ under matched fallback. The comparison varies reasoning mode and token budget jointly.

\begin{table}[!htbp]
\small\centering\setlength{\tabcolsep}{2.5pt}\begin{tabular*}{\columnwidth}{@{\extracolsep{\fill}}lrrrrrr@{}}
\toprule
Model & E & F & RA/F & FB/F & S & S$^\dagger$ \\
\midrule
Qwen4-35B-A3B & 149 & 1 & 1 & 1 & 150 & 150 \\
Qwen3.5-9B & 144 & 6 & 6 & 0 & 144 & 150 \\
GPT-OSS-20B & 88 & 62 & 58 & 7 & 95 & 146 \\
\bottomrule
\end{tabular*}

\caption{Paired Arithmetic outcomes (150 episodes per model). E: exact compilation, all C/S; F: rejected compilation; RA/F and FB/F give C/S on rejected programs with and without reasoning. S and S$^\dagger$ use the non-reasoning and matched fallbacks, respectively. Table~\ref{tab:main} reports S$^\dagger$.}
\label{tab:fb_counts}
\end{table}

\paragraph{Matched fallback replay.} Let $F_i$ indicate compiler rejection on episode $i$, and let $C_i^S$ and $C_i^B$ denote recorded C/S outcomes for SCOPE and RA. We set $C_i^\dagger=C_i^B$ if $F_i=1$ and $C_i^\dagger=C_i^S$ otherwise. The compiler decides whether to reject before interaction, without access to reference semantics or either outcome. For all 69 rejections, the recorded RA trajectory starts from the same public messages with the RA budget and no compiler context. This post-hoc replay yields gains over RA of 4.0 points for Qwen3.5 (95\% CI [1.3, 7.3]) and 6.0 points for GPT-OSS ([2.7, 10.0]). Qwen4 remains at 150/150. The descriptive intervals use 10,000 source-group bootstrap samples with seed 42. Table~\ref{tab:main} and Figure~\ref{fig:paired} report the replay results.

\begin{table}[!htbp]
\small\centering\setlength{\tabcolsep}{2.4pt}\begin{tabular*}{\columnwidth}{@{\extracolsep{\fill}}llrrrrr@{}}
\toprule
Model & Policy & C/S & Q & F & Calls & Time (s) \\
\midrule
Qwen4-35B-A3B & RA & 135 & 2.49 & 3.35 & 3.49 & 10.65 \\
 & S & 150 & 2.49 & 2.49 & 1.03 & 7.47 \\
 & S$^\dagger$ & 150 & 2.49 & 2.49 & 1.03 & 7.55 \\
\midrule
Qwen3.5-9B & RA & 144 & 4.54 & 4.79 & 5.54 & 238.21 \\
 & S & 144 & 3.05 & 3.11 & 1.77 & 17.44 \\
 & S$^\dagger$ & 150 & 2.55 & 2.55 & 1.27 & 25.52 \\
\midrule
GPT-OSS-20B & RA & 137 & 3.11 & 3.92 & 4.11 & 36.40 \\
 & S & 95 & 2.45 & 5.69 & 3.26 & 15.41 \\
 & S$^\dagger$ & 146 & 2.67 & 2.92 & 3.48 & 24.47 \\
\bottomrule
\end{tabular*}

\caption{Arithmetic costs over 150 episodes per model. Q and F give raw and failure-aware mean attempts. Calls include compilation. Time is recorded for RA and S and estimated for S$^\dagger$ by summing component times.}
\label{tab:fb_costs}
\end{table}

For S$^\dagger$ we recompute query counts and penalties from the selected trajectory. On rejection we count calls and tokens for the failed compilation and RA. We estimate latency by adding compiler time, RA wall time and local processing time (Table~\ref{tab:fb_costs}). This estimate holds cache behavior and runtime conditions fixed at their recorded values. Costs for accepted programs are unchanged. The supplement gives input and output token counts by episode.

\paragraph{Evaluation consistency.} We verified accuracy, sufficiency, C/S and acquisition costs against the episode records for 2,364 cross-model runs and 1,526 Qwen4 runs. Three of 9,389 cross-model requests were refused by the infrastructure. For the 68 rejections across Qwen3.5 and GPT-OSS and the single rejection for Qwen4, we verified identical initial public messages and the specified generation settings for each policy. Across all 450 pairs we checked that both policies used the same public task and reference affine expression. We recomputed sufficiency and determined values from the observations and reference expressions. For insufficient traces, we retained the private evaluator's recorded accuracy. All 420 reused evaluations matched the recorded outcome and acquisition count. The supplement provides paired records, request settings without message text, and a script for verifying Arithmetic scores.

\subsection{Structure and failure analysis}
\label{app:diagnostics}
All 150 confirmation Logic episodes have exact minimum nonadaptive set diagnostics: size 1, 2, or 3 with 50 episodes each. There are 18--83 rules, 17--30 variables, and 5--22 legal candidates. The 524-task Arithmetic structural analysis independently establishes the nonzero affine support; the native oracle exposes only allowed leaf values. Queries therefore cannot resolve an error that changes only the goal expression while preserving leaf replies. The game interface can instead expose some predicate errors through pass/fail observations; the controller does not use these observations to repair predicates.
\begin{table}[H]
\small\centering\setlength{\tabcolsep}{4pt}\begin{tabular}{lrrr}
\toprule
Outcome & Logic & Arith. & Game \\
\midrule
Exact & 438 & 381 & 76 \\
Fallback after rejection & 12 & 69 & 0 \\
Invalid executable contract & 0 & 0 & 40 \\
Schema / JSON failure & 0 & 0 & 6 \\
Executable semantic mismatch & 0 & 0 & 10 \\
\bottomrule
\end{tabular}

\caption{Observed compilation outcomes across three models. We classify failures by their observable symptoms when the logs do not establish a cause.}
\end{table}
The failure-cost sensitivity analysis considers fixed and maximum penalties (5, 10, 11, 15, 20, 40 for Logic/Arithmetic and 20, 40, 60, 80, 120, 160 for the game). The ranking depends on the penalty, especially in the game. The full per-method values, paired comparisons, and structure-stratified diagnostics are provided as derived data.
\begin{table}[H]
\small\centering\setlength{\tabcolsep}{3pt}\begin{tabular}{@{}>{\raggedright\arraybackslash}p{.35\columnwidth}>{\raggedright\arraybackslash}p{.61\columnwidth}@{}}
\toprule
Environment & Observed limitation \\
\midrule
AppWorld\newline (train/dev) & No strict gain from lookahead in 30 cases \\[2pt]
DataBench-API\newline (60 dev) & With aggregation available, one static call solved 48 of 57 validated cases \\[2pt]
QA4PC\newline (103 dev) & Depth-3 did not outperform fixed-order or one-step policies \\[2pt]
TurnBench\newline Nightmare\newline (149 held-out) & Depth-3 15.50 vs Answer IG 13.53 $Q+R$ \\
\bottomrule
\end{tabular}

\caption{Applicability boundaries. Development probes are separate from held-out evaluations.}
\end{table}
\begin{figure}[H]
\centering\includegraphics[width=\columnwidth]{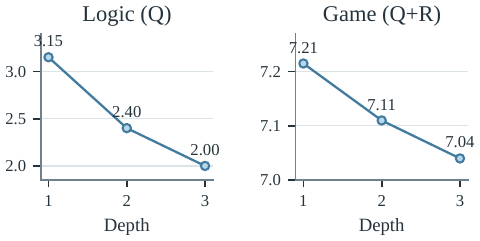}
\caption{Depth comparisons on public-rule Logic with restricted feedback and 149 Classic games. The panels use independent scales.}
\end{figure}
\begin{figure}[H]
\centering\includegraphics[width=\columnwidth]{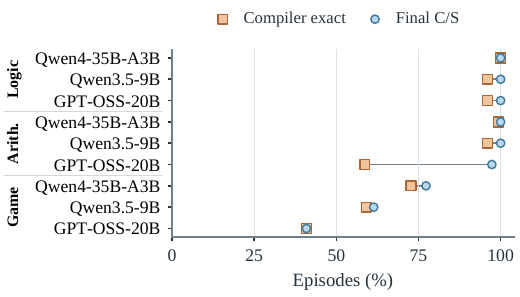}
\caption{Compiler semantic exactness and final C/S. Arithmetic uses matched fallback replay. Even with an inexact program, an agent can succeed if the error leaves the decisive observations unchanged.}
\end{figure}
\begin{figure}[H]
\centering\includegraphics[width=\columnwidth]{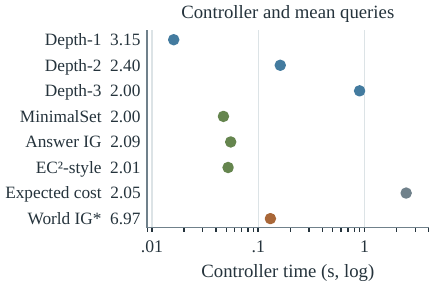}
\caption{Controller efficiency on the separate public-rule Logic cohort. World IG (asterisk) completes 129/150; all other displayed methods complete 150/150.}
\end{figure}

\section{Reproducibility}
The supplement provides metrics, paired estimates, configurations and reproduction scripts. The 2,010 evaluations reuse tasks across conditions and comprise 1,050 CPU controller evaluations, 600 factorial runs (300 replayed) and 360 wording runs (120 replayed). We exclude 48 development runs from the factorial results. Factorial and wording experiments consumed 2,991,791 and 1,445,469 generation tokens, respectively, within their three-million budgets (factorial includes development). The reproduction scripts verify the recorded scores, including the 69 replayed and 381 unchanged Arithmetic trajectories (Appendix~\ref{app:fallback}). Rerunning inference requires the original weights, environments and pinned data. We omit raw logs, model weights and benchmark text with uncertain redistribution rights.

\section{Extended related work}
\label{app:related}
\paragraph{Clarification and acquisition.} Qulac studies clarification in retrieval \citep{qulac}, CLAMBER evaluates ambiguity detection and question quality \citep{clamber}, and IntentSim estimates the value of clarifying an interpretation \citep{intentsim}. Amortized experimental design and strategic test-time acquisition also optimize what to observe next \citep{amortized,curiosity}. Our experiments compare query policies within a common interface. They do not evaluate these systems end to end.

\paragraph{Executable reasoning.} PAL, Faithful CoT and SymbCoT use program execution or symbolic planning to support reasoning \citep{pal,faithfulcot,symbcot}. SatLM establishes correctness conditional on a parsed specification \citep{satlm}. In our setting, each reply further restricts the solutions of that specification.

\paragraph{Decision theory.} Decision trees, cost-sensitive classification, EC$^2$ and decision-region identification formalize the cost of acquiring evidence \citep{hyafil1976,turney1995,golovin2010,javdani2014}. Our use of a uniform distribution for query scoring does not assume the adversarial oracle samples from it. We do not invoke adaptive-submodularity guarantees \citep{adaptsub}.

\end{document}